\documentclass[11pt,a4paper]{article}

\usepackage[utf8]{inputenc}
\usepackage[T1]{fontenc}
\usepackage{lmodern}
\usepackage[margin=2.5cm]{geometry}
\usepackage{microtype}
\usepackage{amsmath,amssymb}
\usepackage{booktabs}
\usepackage{multirow}
\usepackage{threeparttable}
\usepackage{longtable}
\usepackage{array}
\usepackage{graphicx}
\usepackage[table]{xcolor}
\usepackage{tikz}
\usetikzlibrary{positioning,arrows.meta,fit,backgrounds,calc}
\usepackage{pgfplots}
\pgfplotsset{compat=1.17}
\usepgfplotslibrary{groupplots}
\usepackage[numbers,sort&compress]{natbib}
\usepackage{authblk}
\usepackage[hidelinks]{hyperref}
\usepackage[capitalise,noabbrev]{cleveref}
\usepackage{siunitx}
\newif\iffinal
\finaltrue

\newcommand{\cfg}[1]{\textsf{#1}}
\definecolor{acc}{HTML}{1B7837}
\definecolor{rej}{HTML}{B2182B}
\definecolor{ink}{HTML}{333333}

\title{Noise Is Cheap, Truncation Is Not:\\
Retraining-Free Compression and Edge Deployment of a\\
Transformer-to-Gradient-Boosting Emergency Triage Model\\
under a Non-Inferiority Rule}

\author[1,2]{Mohammed Berrajaa}
\author[2]{Daniel Balouek}
\author[1,3]{Slim Hammadi}
\author[4,5]{\'Edouard Lansiaux\thanks{Corresponding author: \texttt{edouard1.lansiaux@chu-lille.fr}}}
\affil[1]{Centrale Lille, Universit\'e de Lille, France}
\affil[2]{IMT Atlantique, Inria, Nantes, France}
\affil[3]{CRIStAL, UMR CNRS 9189, Centrale Lille, France}
\affil[4]{Emergency Department, CHU de Lille, France}
\affil[5]{STaR-AI Research Group, Lille, France}
\date{}

\begin{document}
\maketitle

\begin{abstract}
Clinical NLP models are typically validated on decision quality alone; the
runtime cost of that quality---latency, memory, energy---is rarely measured,
yet it determines whether a validated model can run on the modest hardware
that hospitals actually own. We study this gap on a French-language emergency
triage model that feeds the \texttt{[CLS]} embedding of a fine-tuned FlauBERT
encoder, concatenated with ten structured variables, into an XGBoost head.
We evaluate ten retraining-free compression configurations (thread tuning,
sequence-length reduction, dynamic INT8 quantisation, padding bucketing,
simulated INT4, structured pruning, representation distillation) and
adjudicate each with a pre-specified non-inferiority rule: a paired-bootstrap
one-sided 95\% upper bound on the degradation of quadratic-weighted kappa,
macro-F1 and mean absolute error must fall below a 0.05 margin for all three
metrics jointly. Six configurations pass and four fail, including the fastest
($78\times$). The retained configuration loses 0.011 weighted kappa and changes
the predicted level of 6 of 400 patients, all by one level; under load on two
wattmeter-instrumented Grid'5000 nodes it cuts median latency by
$2.0$--$3.9\times$ and energy per prediction by $2.9$--$6.0\times$, and the
throughput gain widens to $5.4\times$ under a 4-core envelope. Two findings
generalise beyond triage. First, in a transformer-to-tree pipeline, simulated
INT4 weight noise passes the rule while truncating inputs to 64 tokens fails
it: removing information is more harmful than perturbing it. Second, accuracy
deltas alone are not a deployment decision; an a-priori margin with paired
uncertainty is. We complement the measurements with a systematic review
(PRISMA 2020) of 30 edge-ML deployment papers, which shows that accuracy dominates
reported model metrics, CPU load is reported by only 2 papers, and measured
attack resistance by only 3.
\end{abstract}


\section{Introduction}
\label{sec:intro}

Emergency department (ED) triage assigns each arriving patient an urgency
level that determines waiting time and care pathway. In France it relies on
the FRENCH scale (\emph{FRench Emergency Nurses Classification in Hospital})
\citep{taboulet2009french}, which grades urgency into five levels, with level
3 split into 3A and 3B, i.e.\ six operational classes. Triage is performed in
minutes, from a free-text chief complaint and a set of vital signs, under a
cognitive load that peaks precisely when crowding makes accuracy most
valuable. Reported inter-rater agreement on referent scenarios is moderate:
linear-weighted $\kappa=0.52$ (quadratic $0.69$) among registered nurses and
$0.31$ (quadratic $0.44$) among nursing students, over 8{,}151 triage results
\citep{aubrion_french_esi}.

The structure of the task---free text plus structured variables, an ordinal
categorical output, an explicit reference grid---makes it a natural target for
clinical NLP \citep{lansiaux2024ajem}. A recent comparison of three
architectures on French ED data identified a hybrid model, here called
UrgentiaParse, as the best performer \citep{lansiaux2026jmir,lansiaux2025bdcat}: a FlauBERT
encoder \citep{le2020flaubert} produces a contextual representation of the
chief complaint, which is concatenated with structured variables and
classified by gradient-boosted trees \citep{chen2016xgboost}. That study
reports micro-F1 0.900, macro-F1 0.894 and quadratic-weighted $\kappa=0.800$
against a senior-clinician consensus on 657 visits. It reports no latency, no
memory footprint and no energy figure.

This omission is the norm rather than the exception (\cref{sec:review}), and
it matters for three reasons. First, a decision-support tool is only useful if
its answer arrives before the nurse has committed to a level. Second,
hospitals rarely run inference on recent accelerators; the realistic target is
a shared CPU node or an on-premises edge server. Third, a model placed on the
EU market as clinical decision-support software falls under Rule~11 of the
Medical Device Regulation \citep{mdr2017,mdcg2019_11}, so any modification of
the deployed artefact---compression included---must be justified as not
degrading clinical performance. Retraining, in particular, would trigger a new
end-to-end clinical validation.

These constraints define our question: \emph{how far can a validated hybrid
clinical model be compressed, without any retraining, before its decisions
change in a way that matters---and what does that compression buy on real,
instrumented hardware?}

\paragraph{Contributions.}
\begin{enumerate}
  \item A \textbf{decision procedure} for post-training compression of
  clinical models: a pre-specified non-inferiority margin, paired-bootstrap
  one-sided bounds, and a joint criterion over three ordinal-aware metrics.
  Applied to ten configurations, it rejects four, including the fastest one
  (\cref{sec:decision,sec:res-quality}).
  \item An empirical finding specific to \textbf{transformer-to-tree
  pipelines}: because the tree head is piecewise constant in the embedding,
  unstructured weight noise (even simulated INT4) rarely crosses a split
  threshold, whereas input truncation removes information systematically and
  fails the rule (\cref{sec:mechanism}).
  \item A \textbf{full serving-cost characterisation}---latency percentiles,
  throughput, saturation, wattmeter-measured joules per prediction---on two
  heterogeneous Grid'5000 nodes \citep{balouek2013grid5000} and three
  kernel-enforced resource envelopes (\cref{sec:res-deploy,sec:res-envelope}).
  \item A \textbf{systematic review} (PRISMA 2020) of 30 edge-ML deployment papers
  quantifying what the field measures and what it omits
  (\cref{sec:review}).
\end{enumerate}

We are explicit about what this work does \emph{not} show: it does not
establish the clinical validity of the triage model, which requires a
prospective evaluation; it establishes that a model's decisions can be
preserved under compression, and prices that operation.

\section{Background and Related Work}
\label{sec:related}

\paragraph{Hybrid encoder-to-tree pipelines.}
Feeding transformer embeddings into gradient-boosted trees is common in
clinical and tabular settings, where trees remain strong on heterogeneous
structured features \citep{grinsztajn2022tree}, handle missing values
natively \citep{chen2016xgboost}, and admit exact, fast Shapley attributions
\citep{lundberg2020trees}. The compression literature, however, overwhelmingly
studies end-to-end neural classifiers, where quantisation noise is averaged
over successive differentiable layers
\citep{jacob2018quantization,zafrir2019q8bert,gholami2021survey}. In a hybrid
pipeline the perturbed embedding is thresholded by trees learned in full
precision: the output is a step function of the encoder's output, a regime
that, to our knowledge, has not been characterised for post-training
compression.

\paragraph{Post-training compression of transformers.}
Dynamic INT8 quantisation of linear layers is calibration-free and widely
deployed \citep{paszke2019pytorch,zafrir2019q8bert}. Structured pruning
\citep{michel2019heads} and knowledge distillation
\citep{hinton2015distilling,sanh2019distilbert} usually recover accuracy only
after fine-tuning. \citet{hooker2019forget} showed that compression can
preserve aggregate accuracy while disproportionately affecting specific
examples, which motivates per-patient flip analysis rather than aggregate
metrics alone.

\paragraph{Non-inferiority and energy reporting.}
Non-inferiority testing with a pre-specified margin is standard in clinical
trials \citep{wellek2010testing} but is rarely applied to model compression,
where results are usually reported as accuracy--latency Pareto fronts.
Separately, calls for systematic energy reporting in ML
\citep{strubell2019energy,henderson2020reporting} have had limited uptake in
edge deployment work (\cref{sec:review}).

\section{What the Edge-ML Deployment Literature Measures}
\label{sec:review}

\subsection{Protocol}
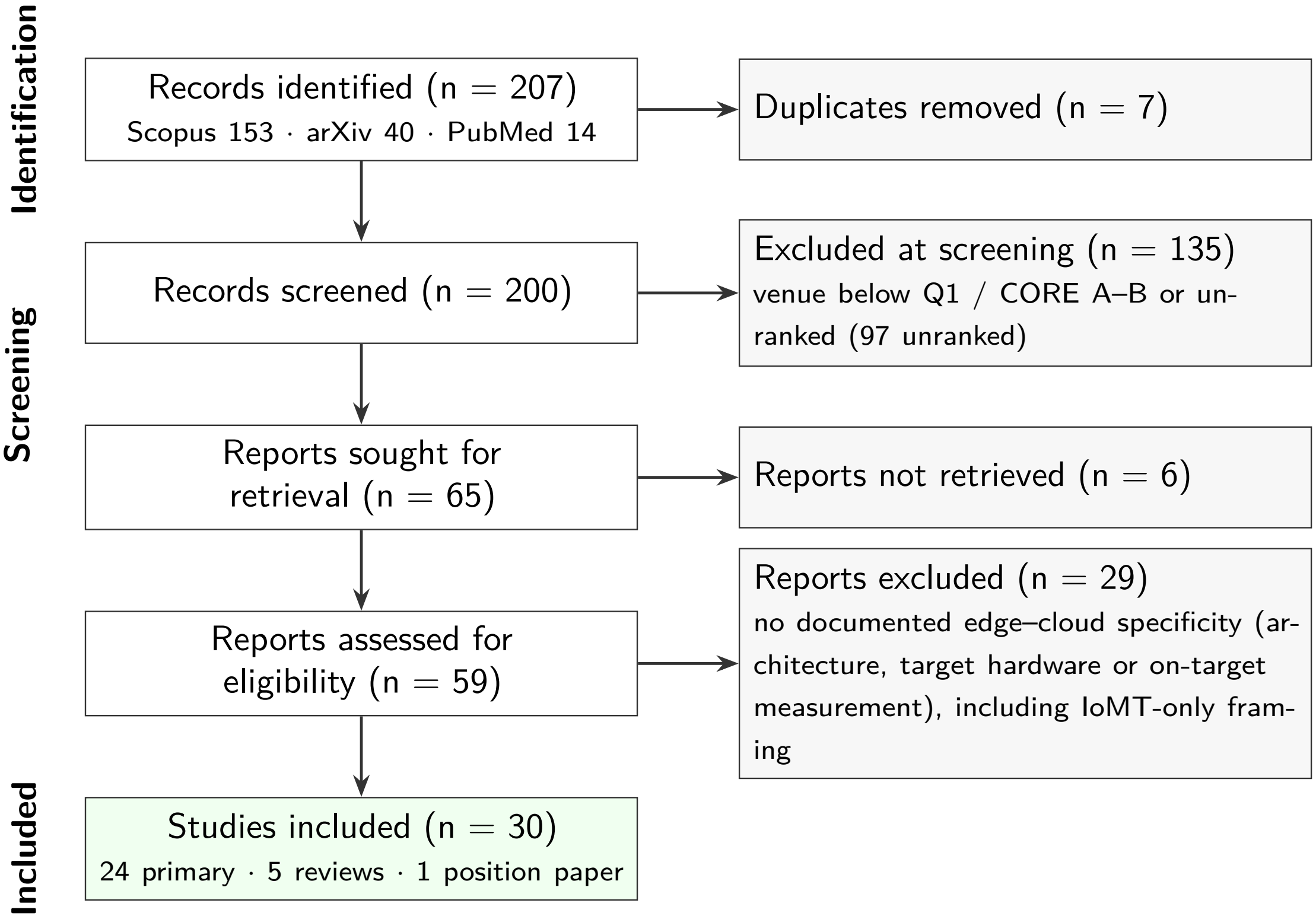
\begin{figure}[t]
\centering
\resizebox{0.92\linewidth}{!}{%
\begin{tikzpicture}[
  font=\sffamily\small,
  b/.style={draw=ink, align=center, text width=5.2cm, minimum height=1.0cm, inner sep=4pt},
  exc/.style={draw=ink, align=left, text width=5.4cm, minimum height=1.0cm, inner sep=4pt, fill=gray!6},
  stage/.style={font=\sffamily\small\bfseries, rotate=90, anchor=south},
  arr/.style={-{Stealth[length=2.2mm]}, thick, color=ink}
]
\node[b] (id) {Records identified (n = 207)\\\scriptsize Scopus 153 $\cdot$ arXiv 40 $\cdot$ PubMed 14};
\node[exc, right=1.0cm of id] (dup) {Duplicates removed (n = 7)};
\node[b, below=0.8cm of id] (scr) {Records screened (n = 200)};
\node[exc, right=1.0cm of scr] (exs) {Excluded at screening (n = 135)\\\scriptsize venue below Q1 / CORE~A--B or unranked (97 unranked)};
\node[b, below=0.8cm of scr] (sought) {Reports sought for retrieval (n = 65)};
\node[exc, right=1.0cm of sought] (nr) {Reports not retrieved (n = 6)};
\node[b, below=0.8cm of sought] (elig) {Reports assessed for eligibility (n = 59)};
\node[exc, right=1.0cm of elig] (exe) {Reports excluded (n = 29)\\\scriptsize no documented edge--cloud specificity (architecture, target hardware or on-target measurement), including IoMT-only framing};
\node[b, below=0.8cm of elig, fill=green!6] (inc) {Studies included (n = 30)\\\scriptsize 24 primary $\cdot$ 5 reviews $\cdot$ 1 position paper};
\draw[arr] (id) -- (scr); \draw[arr] (scr) -- (sought); \draw[arr] (sought) -- (elig); \draw[arr] (elig) -- (inc);
\draw[arr] (id) -- (dup); \draw[arr] (scr) -- (exs); \draw[arr] (sought) -- (nr); \draw[arr] (elig) -- (exe);
\node[stage] at ($(id.west)+(-0.35,0)$) {Identification};
\node[stage] at ($(scr.west)!0.5!(sought.west)+(-0.35,0)$) {Screening};
\node[stage] at ($(inc.west)+(-0.35,0)$) {Included};
\end{tikzpicture}}
\caption{PRISMA 2020 flow diagram of the systematic review.}
\label{fig:prisma}
\end{figure}

We conducted a systematic review reported according to PRISMA 2020
\citep{page2021prisma}; the selection flow is shown in \cref{fig:prisma}.
Queries combined five conjunctive blocks: deployment (\emph{edge computing,
cloudlets, fog computing, docker, containerisation, deployment}); performance
(\emph{latency, throughput, cache, KPIs, accuracy}); optimisation
(\emph{quantization, pruning, ONNX, TensorRT}); learning (\emph{deep learning,
machine learning, LLM}); and application (\emph{emergency, triage,
healthcare}). Scopus, arXiv and PubMed were queried programmatically (search
closed 26~May~2026).

The search returned 207 records (Scopus 153, arXiv 40, PubMed 14); 7
duplicates were removed. At screening, a venue-quality criterion retained Q1
journals and CORE~A/B conferences (65 of 200 records; 97 of the excluded
records came from unranked venues). Six reports could not be retrieved; of the
59 assessed, 30 were included and coded on eight fields (edge--cloud
configuration, server and architecture, model, reported latency, technical
specifics, ISO/IEC 25010 quality characteristics, security dimensions,
motivated verdict). Full texts were assessed against a single main
eligibility criterion: the work had to document an edge--cloud technical
specificity, i.e.\ an architecture, a named target hardware, or a measurement
performed on that hardware. Works merely stating that a model ``would suit
edge deployment'' were excluded, as were works whose only framing was the
Internet of Medical Things (IoMT) without any such edge--cloud specificity;
IoMT works that did document one were retained. In total, 29 of the 59
assessed reports were excluded on these grounds.

\paragraph{Deviations and scope.} Three planned sources (IEEE Xplore, ACM
Digital Library, Google Scholar) could not be queried through their APIs and
are not covered, which biases the corpus against computer-engineering venues.
The venue-quality criterion trades recall for evidence quality. Keyword
matching on the application block admitted several non-clinical edge-ML works
(e.g.\ volcanic-ash nowcasting, UAV landing, building-fire monitoring); we
kept them because they document transferable deployment practice. The review
therefore characterises \emph{measurement practice} in edge-ML deployment
research, not the clinical effectiveness of edge triage systems. The full
per-paper extraction is given in \cref{app:corpus}.

\subsection{Findings}
Of the 30 papers, 24 are primary studies (implementation or simulation), 5
are reviews and 1 is a position paper. No team affiliated in France appears in
the corpus.

\paragraph{Model metrics are accuracy-centred.} The corpus reports 58
model-quality indicator occurrences; accuracy alone accounts for 22 (37.9\%),
ahead of precision/recall (14), F1 (11), error metrics (5) and AUC (4). Five
papers report no model-quality metric at all: they optimise a system without
measuring the effect on predictions. For an ordinal, class-imbalanced task
such as triage, where the rarest levels are the costliest to miss, accuracy is
a misleading target.

\paragraph{Cost is measured more than quality, but unevenly.} There are 79
resource-indicator occurrences. Latency is reported by 22/30 papers, energy
by 13, parameter/FLOP counts by 11, model size by 8, memory by 7, bandwidth by
7, throughput by 6, makespan by 3, and CPU load by only 2. Carbon accounting
appears in 3 papers. Eleven papers report at most one resource indicator.
What happens when several requests arrive at once---the defining condition of
an ED surge---is thus poorly documented.

\paragraph{Privacy is asserted more than measured.} Security or privacy is
addressed in 23/30 papers (45 occurrences): federated learning (9), local
processing (8), HIPAA/GDPR compliance (8), encryption or signatures (6).
Measured resistance to attack (re-identification, membership inference,
FAR/FRR) appears in only 3 papers, as do adversarial robustness and attack
detection.

\paragraph{The three concerns are rarely joint.} Only 8 papers (26.7\%)
address model optimisation, resource management and security together; the
most frequent pairing (10 papers) is optimisation plus security without
resource management.

\Cref{tab:gaps} summarises the four resulting blind spots and how the present
work addresses each.

\begin{table}[t]
\centering
\small
\caption{Blind spots in the reviewed corpus and status in this work.}
\label{tab:gaps}
\begin{tabular}{@{}lp{4.4cm}p{3.6cm}p{4.2cm}@{}}
\toprule
ID & Blind spot & Evidence in corpus & This work \\
\midrule
V1 & Accuracy-centred evaluation & 22/58 model indicators & Addressed (\cref{sec:metrics}) \\
V2 & Privacy asserted, not measured & 3/30 measure attack resistance & \textbf{Partially} (\cref{sec:limits}) \\
V3 & Serving capacity undocumented & 2/30 report CPU load & Addressed (\cref{sec:res-deploy}) \\
V4 & Compression, resources, security apart & 8/30 treat all three & Addressed (\cref{sec:system}) \\
\bottomrule
\end{tabular}
\end{table}

\section{System and Model}
\label{sec:system}

\subsection{Deployed serving chain}
\begin{figure}[t]
\centering
\resizebox{\linewidth}{!}{%
\begin{tikzpicture}[
  font=\sffamily\small,
  box/.style={draw=ink, rounded corners=2pt, align=center, minimum height=1.0cm, inner sep=4pt, fill=white},
  db/.style={box, fill=gray!8},
  arr/.style={-{Stealth[length=2.2mm]}, thick, color=ink},
  darr/.style={arr, dashed}
]
\node[box, fill=blue!6] (client) {Nurse UI /\\load generator};
\node[box, right=1.1cm of client, fill=violet!8] (gw) {API gateway\\\scriptsize TLS, routing, metrics};
\node[box, above=0.7cm of gw, fill=red!7] (auth) {Auth service\\\scriptsize HMAC-SHA256 tokens};
\node[box, right=1.8cm of gw, fill=orange!8, text width=6.4cm] (inf) {%
  \textbf{Inference service (single model)}\\[2pt]
  \scriptsize tokenizer $\rightarrow$ FlauBERT encoder (12 blocks, 138.2\,M)\\
  \scriptsize $[\mathrm{CLS}]\in\mathbb{R}^{768} \oplus$ 10 structured vars $\rightarrow \mathbb{R}^{778}$\\
  \scriptsize $\rightarrow$ XGBoost (200 trees, depth $\le 6$) $\rightarrow$ FRENCH level\\
  \scriptsize + TreeSHAP attributions in the same call};
\node[box, above=0.7cm of inf, fill=green!7, text width=6.4cm] (opt) {%
  \textbf{Offline compression} (no retraining of the head)\\
  \scriptsize quantisation $\cdot$ length $\cdot$ pruning $\cdot$ distillation $\rightarrow$ frozen, versioned encoder artefact};
\node[db, below=0.8cm of inf, text width=6.4cm] (dbs) {%
  \textbf{Persistence}\\
  \scriptsize patients (pseudonymous IDs) $\cdot$ predictions (level, score, SHAP, latency, node, user)\\
  \scriptsize append-only event log (UPDATE/DELETE revoked for app role)};
\draw[arr] ([yshift=2mm]client.east) -- ([yshift=2mm]gw.west);
\draw[arr] ([yshift=-2mm]gw.west) -- node[below, font=\scriptsize, yshift=-1mm] {level + SHAP} ([yshift=-2mm]client.east);
\draw[arr] (gw) -- node[left, font=\scriptsize] {verify} (auth);
\draw[arr] ([yshift=2mm]gw.east) -- node[above, font=\scriptsize] {+ identity} ([yshift=2mm]inf.west |- gw.east);
\draw[arr] ([yshift=-2mm]inf.west |- gw.east) -- ([yshift=-2mm]gw.east);
\draw[darr] (opt) -- (inf);
\draw[arr] (inf) -- (dbs);
\end{tikzpicture}}
\caption{Measured serving chain. Authentication is enforced at the gateway
\emph{before} routing, so an unauthenticated request never reaches the model.
Compression is applied offline to the encoder; the service always serves a
frozen artefact, so configurations can be swapped without touching the rest of
the system.}
\label{fig:arch}
\end{figure}
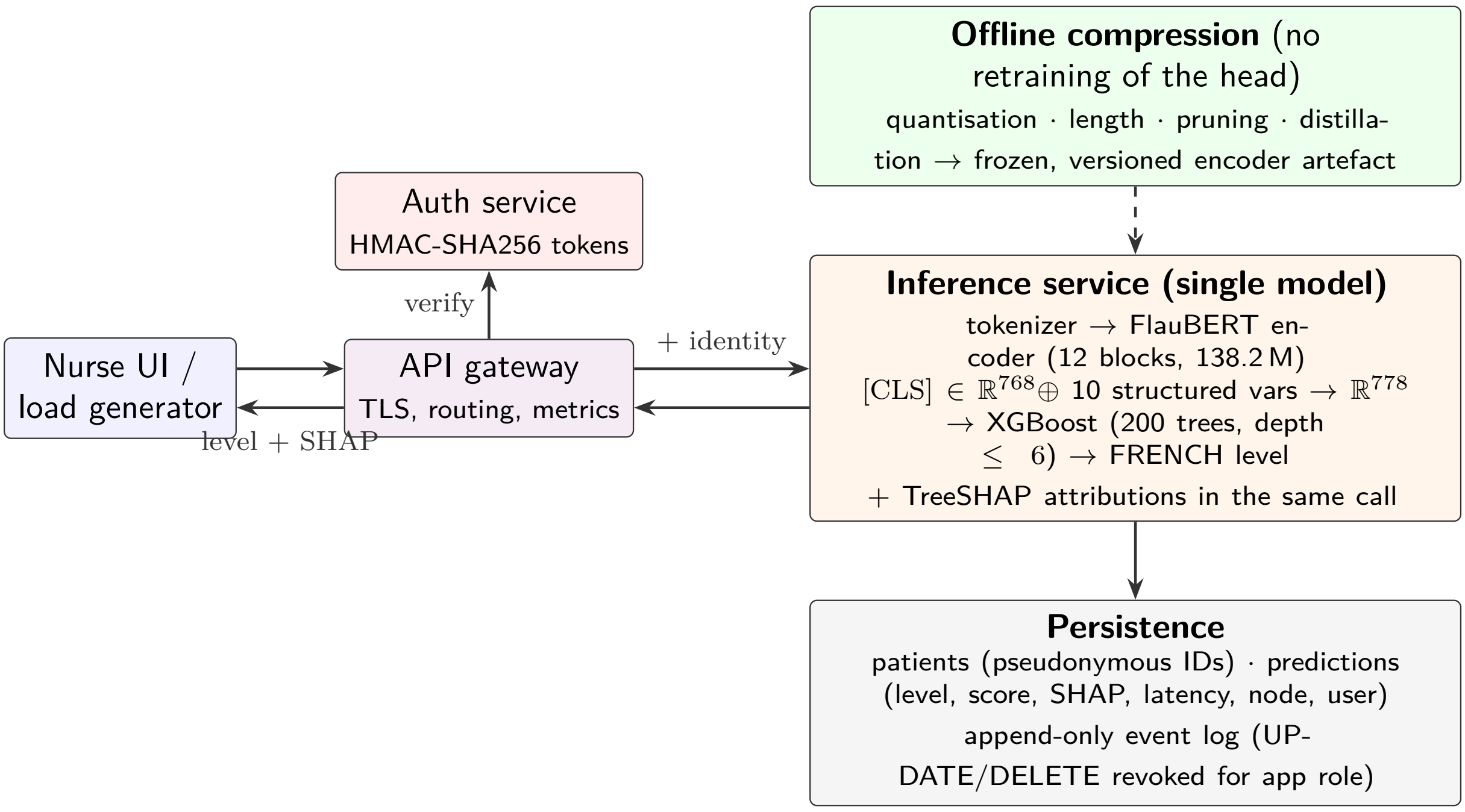

\Cref{fig:arch} shows the chain that is actually deployed and measured. Each
component runs in its own container, either on a private network within one
node or across nodes of the testbed's production network. A broader target
architecture (EHR interoperability via FHIR/HL7, a reinforcement-learning
resource manager, drift dashboards, an ED digital twin) exists as design or
code but is \emph{not} part of any measurement reported here.

Three design choices are directly motivated by the regulatory status of
clinical decision support. \emph{Access control precedes computation}: the
gateway validates every protected request with the authentication service
before routing, making authentication an architectural property rather than an
application check that could be omitted. \emph{Traceability is a schema
constraint}: the event log is append-only for the application role, so a
rendered decision cannot be deleted by the service that produced it, and every
prediction is linked to a named user and serving node. \emph{One model, no
orchestration}: although three architectures are implemented
\citep{lansiaux2026jmir,lansiaux2025bdcat}, only UrgentiaParse is served. Without fusion or
synchronisation, observed latency is attributable to the model alone, and the
functional surface subject to audit is minimal. Explanations are part of the
same call, so they always refer to the prediction actually returned. An
end-to-end test run at each start-up checks that unauthenticated calls and wrong
passwords are rejected, that a valid token yields a level with attributions,
that the prediction is persisted, and that TLS and metrics endpoints respond.

\subsection{Model}
UrgentiaParse processes the two modalities with the model family suited to
each and fuses them late. The structured stream (age, sex, heart rate,
systolic and diastolic pressure, SpO$_2$, temperature, pain, Glasgow score,
shock index) is encoded and standardised with a scaler frozen at training. The
text stream (admission reason and circumstances as typed by the triage nurse,
in clinical French with abbreviations, negations and typos) is encoded by a
fine-tuned FlauBERT-base. The 768-dimensional \texttt{[CLS]} vector is
concatenated with the 10 structured variables and passed to a multiclass
XGBoost head, which handles missing vital signs through learned default
directions. Attributions are computed with TreeSHAP \citep{lundberg2020trees}.

Training followed a two-stage procedure. The encoder
(\texttt{flaubert\_base\_cased}) was first fine-tuned for 3 epochs through a
temporary linear classification head on the \texttt{[CLS]} token (AdamW,
learning rate $2\times10^{-5}$ for the encoder and $2\times10^{-4}$ for the
temporary head, batch size 16, unweighted cross-entropy, inputs truncated and
padded to 512 tokens, i.e.\ the length of the reference configuration \cfg{C0}). The temporary head was then discarded, \texttt{[CLS]}
embeddings were extracted with the frozen encoder, and the XGBoost head was fit
on the 778-dimensional concatenation (\texttt{multi:softprob}, 200 trees,
maximum depth 6, learning rate 0.1, row and column subsampling 0.8, seed 42).

The encoder holds 138.2\,M parameters (553.0\,MB in FP32); the head occupies
2.42\,MB. Essentially all cost is in the encoder, which is therefore the sole
target of compression.

\section{Data}
\label{sec:data}

\paragraph{Two data sources.} Training and evaluation use two distinct,
pseudonymised data sources from the adult ED of CHU de Lille. No model input is
a direct identifier. Processing falls under the French CNIL reference
methodology MR-004 (research not involving human participants), with the
corresponding compliance commitment and entry in the institution's record of
processing activities; the data controller approved publication of this work.

\paragraph{Training data.} The model was trained on a retrospective export
covering 2018--2023. Training labels are not the nurse's raw triage: they are
recomputed per visit by a deterministic implementation of the FRENCH v2 grid
from the recorded complaint and vital signs. Because the export contains no
comorbidity field, level 3A (which requires a comorbidity) is unreachable; the
classes present collapse into five contiguous numerical classes, which is why
the head has five outputs. After cleaning, the export comprises 340{,}536 visits, split into
training ($\approx$238{,}375; 70\%), validation ($\approx$51{,}080; 15\%) and
test ($\approx$51{,}081; 15\%) partitions, stratified on the label with a fixed
seed (42).

\paragraph{Evaluation cohort.} All quality measurements use $n=400$ visits
from the test partition of the 2018--2023 export, which was never used for
training, so memorisation cannot mask encoder perturbations. Visits were taken
in order within each level so that the class proportions match those of the
consensus-labelled cohort of the published comparative study
\citep{lansiaux2026jmir}: level 1, 0.6\%; level 2, 13.1\%; level 3B, 53.9\%;
level 4, 18.0\%; level 5, 14.5\%; no visit at level 3A or 6.

\paragraph{Reference standard.} The reference level of each of the 400 visits
is a senior-clinician consensus established specifically for this work: two
senior emergency physicians assigned a FRENCH level independently, and a third
adjudicated disagreements. Training labels, by contrast, come from the
deterministic rule described above.

\paragraph{How to read absolute values.} The model is trained on rule-derived
labels and evaluated against clinician consensus, with an artefact trained on
different data from the published one and on a different evaluation sample.
Absolute metric values reported below are therefore not comparable with the
published results \citep{lansiaux2026jmir}; the gap between approximating a
reference algorithm and achieving clinical validity has been analysed
specifically for AI emergency triage in \citep{eimliateu2026}. The object of
this paper is the \emph{paired} comparison between the reference model and its
compressed variants: the same patients are presented to every configuration,
against the same target, and no data is used to retrain or recalibrate
anything.

\paragraph{Sequence length.} Over 3{,}000 tokenised complaints, the median
length is 53 tokens, the 95th percentile 243 and the 99th 349.

\paragraph{Separation of environments.} No real patient record is ever sent to
the shared testbed. Load campaigns use synthetic patients exclusively. Quality
is therefore measured on real data in a controlled environment and serving
cost on synthetic data on the testbed; we report them as such.

\section{Compression Configurations}
\label{sec:methods}

The head, tokenizer, scaler and imputation conventions are never modified.
Every configuration is loaded through the same model class used at training
time, and equivalence between the measurement path and the original
prediction path is checked by assertion.

\paragraph{Thread tuning and sequence length.} \cfg{C1} sets intra-op
parallelism to 6 threads. \cfg{C2} reduces the maximum length from 512 to 128
tokens, between the median and the 95th percentile. \cfg{C5} truncates to 64
tokens and is designed as a break test.

\paragraph{Dynamic INT8 quantisation (\cfg{C3}).} Weights of the 72 linear
layers inside the 12 attention and feed-forward blocks are quantised
per-channel (symmetric weights, asymmetric activations, scales computed on the
fly). Embedding tables, layer norms, softmax and the pooled vector stay in
FP32. Per-channel granularity is a necessity here rather than a refinement:
noise is not averaged by downstream layers but propagates directly to
full-precision tree thresholds. Dynamic quantisation needs no calibration set,
which is why it is used whereas static quantisation and quantisation-aware
training are excluded.

\paragraph{Padding bucketing (\cfg{C4}).} \cfg{C3} plus padding to a small set
of length buckets instead of the fixed maximum. Because the attention mask
ignores padding, outputs are numerically identical to \cfg{C3}; only compute
changes. \cfg{C4} is the proposed deployment configuration.

\paragraph{Simulated INT4 (\cfg{C6}).} Per-channel rounding to 4 bits followed
by dequantisation to FP32 before computation. No native INT4 kernel exists in
our stack, so \cfg{C6} is a \emph{quality probe only}; no speed-up is
claimed.

\paragraph{Structured pruning (\cfg{C7}, \cfg{C8}).} Feed-forward width
reduction: in each block, intermediate neurons ($768\rightarrow3072\rightarrow768$)
are scored by the squared norm of their incoming weights, the top fraction is
kept, and smaller dense layers are rebuilt---actual matrix shrinkage, not
zero-masking. A sweep from 10\% to 40\% (\cref{tab:prune}) sets the operating
point at 30\% (138.2\,M $\rightarrow$ 121.2\,M parameters). \cfg{C8} adds INT8
quantisation.

\paragraph{Representation distillation (\cfg{C9}).} The student is the first
four blocks of the fine-tuned encoder; only a small linear projection is
trained to align the student's \texttt{[CLS]} with the frozen teacher's, on
800 complaints disjoint from the evaluation cohort, without any clinical label.
Alignment error falls from 0.2238 to 0.1519 in three epochs; the student has
82.1\,M parameters. INT8 is then applied.

\Cref{tab:configs} lists all configurations. Each adds a single lever to its
predecessor so that every measured difference is attributable to one change.
Two configurations (\cfg{C5}, \cfg{C6}) are designed to probe failure; without
them the campaign would map trade-offs but no limits.

\begin{table}[t]
\centering
\small
\caption{The ten measured configurations. \cfg{C0}--\cfg{C6} form the initial
scope; \cfg{C7}--\cfg{C9} explore techniques that the no-retraining constraint
was expected to defeat.}
\label{tab:configs}
\begin{tabular}{@{}lllcl@{}}
\toprule
Cfg. & Encoder & Max len & Threads & Change w.r.t.\ predecessor \\
\midrule
\cfg{C0} & FP32 & 512 & 1 & Reference: model as trained \\
\cfg{C1} & FP32 & 512 & 6 & Intra-op parallelism \\
\cfg{C2} & FP32 & 128 & 6 & Length set between median and P95 \\
\cfg{C3} & INT8 & 128 & 6 & Dynamic per-channel quantisation (72 linear layers) \\
\cfg{C4} & INT8 & 128 & 6 & Padding bucketing --- \textbf{proposed} \\
\cfg{C5} & INT8 & 64 & 6 & Aggressive truncation (break test) \\
\cfg{C6} & INT4 (sim.) & 128 & 6 & Reduced-precision probe, no native kernel \\
\cfg{C7} & FP32, pruned & 128 & 6 & Structured FFN pruning ($-30\%$ neurons) \\
\cfg{C8} & Pruned + INT8 & 128 & 6 & Pruning combined with quantisation \\
\cfg{C9} & Distilled + INT8 & 128 & 6 & 4-block student + trained adapter \\
\bottomrule
\end{tabular}
\end{table}

\section{Metrics and Decision Rule}
\label{sec:metrics}

\paragraph{Decision quality.} The primary metric is quadratic-weighted
$\kappa$ \citep{cohen1968weighted}, which respects the ordinal scale (confusing
levels 1 and 5 costs more than 4 and 5). Macro-F1 weights all classes equally
and exposes the collapse of a rare class that micro-F1 would hide. Mean
absolute error (MAE) on levels measures the amplitude of disagreements. We
also report expected calibration error (ECE, 10 bins, global and per class)
\citep{guo2017calibration}, since the argmax can stay fixed while probabilities
drift, and per-class confusion matrices with a fixed class order.

\paragraph{Label-free diagnostics.} Because the question is whether the
compressed model behaves like the reference, we favour paired diagnostics that
need no ground truth: the \emph{flip rate} (share of patients whose predicted
level differs from \cfg{C0}, with direction and size of each flip), and the
cosine similarity and L2 distance between pooled embeddings.

\paragraph{Serving cost.} Latency percentiles (P50/P95/P99) measured
client-side by the load generator and server-side in the database; sustained
throughput at increasing concurrency with automatic saturation detection;
success rate; peak resident memory and on-disk size; and energy per prediction,
obtained by trapezoidal integration of wattmeter power over the exact window of
each test divided by the number of requests served.

\subsection{Non-inferiority rule}
\label{sec:decision}
For each configuration $c$ and each metric $m\in\{\kappa,\text{F1}_\text{macro},\text{MAE}\}$
we define the degradation $\Delta_m(c)=m(\cfg{C0})-m(c)$ for $\kappa$ and
F1, and $\Delta_m(c)=m(c)-m(\cfg{C0})$ for MAE, and test
\[
H_0:\ \Delta_m(c)\ge \delta \quad\text{vs.}\quad H_1:\ \Delta_m(c)<\delta,
\qquad \delta=0.05,
\]
with $\delta$ fixed a priori. The upper bound $U_m(c)$ is the 95th percentile
of $2{,}000$ \emph{paired} bootstrap replicates of $\Delta_m(c)$
\citep{efron1993bootstrap}: the same patient indices are resampled for the
reference and the variant, since the quantity of interest is a difference
between two strongly correlated metrics. A configuration is \emph{retained}
iff $U_m(c)<\delta$ for all three metrics jointly. Serving-cost indicators do
not enter the rule; they only rank configurations already retained. A fast,
rejected configuration stays rejected.

The same numerical margin is not equally strict across metrics: relative to a
reference $\kappa$ above 0.9 it is a modest loss, whereas relative to a
reference MAE of 0.055 it is severe. This asymmetry is a deliberate choice.
Regarding multiplicity, the chain $\cfg{C1}\rightarrow\cfg{C2}\rightarrow\cfg{C3}\rightarrow\cfg{C4}$
was pre-specified as a fixed-sequence procedure, which controls the
family-wise error rate without adjustment \citep{wellek2010testing}; verdicts
for \cfg{C5}--\cfg{C9}, which branch off that chain, should be read as
exploratory.

\section{Experimental Setup}
\label{sec:setup}

\paragraph{Unit benchmarks.} Batch size 1, after warm-up, on a workstation.
These numbers rank configurations by relative cost; they are not
production-grade tail latencies.

\paragraph{Load campaigns.} Only the six configurations retained by the
decision rule were deployed on instrumented hardware: measuring the energy of
a clinically unacceptable configuration would produce an attractive but unusable
number. We used two deliberately different Grid'5000 nodes, both equipped with
wattmeters: \emph{Rennes/paradoxe}, a recent dual-socket node (52 cores,
384\,GiB), and \emph{Nancy/gros}, an older single-socket node (18 cores,
96\,GiB). Each configuration was tested at concurrency 8 and 32.

\paragraph{Resource envelopes.} Target edge hardware was emulated by
kernel-enforced CPU and memory caps: profile~A (8 cores, 8\,GiB), B (12 cores,
16\,GiB) and C (4 cores, 8\,GiB), each at concurrency 1, 4 and 8.

\paragraph{What cannot be measured.} The wattmeter reads the whole physical
node, not the capped cgroup; no energy figure from the envelope campaign
represents an embedded device, and we report only latency, throughput and
success rate there. The testbed offers no ARM hardware and our inference stack
has no GPU path; envelopes reproduce CPU and memory budgets, not instruction
sets or accelerators.

\paragraph{Reproducibility incident.} Library versions are pinned and
verified at each run. During the study, a silent upgrade of the model library
(a side effect of installing graph-export tooling) shifted predictions lying
close to a tree threshold. All measurements were recomputed after reverting,
and the version check now fails loudly. This is a direct, practical instance of
the threshold sensitivity discussed in \cref{sec:mechanism}.

\section{Results}
\label{sec:results}

\subsection{Decision quality}
\label{sec:res-quality}

\begin{table}[t]
\centering
\small
\caption{Decision quality on the evaluation cohort ($n=400$). Flip rate is the
share of patients whose predicted level differs from \cfg{C0}. \cfg{C0}/\cfg{C1}
and \cfg{C3}/\cfg{C4} are identical by construction.}
\label{tab:quality}
\begin{tabular}{@{}lccccccc@{}}
\toprule
Cfg. & $\kappa_w$ & F1$_\text{macro}$ & MAE & ECE & Flip rate & Cos.\ to \cfg{C0} & L2 to \cfg{C0} \\
\midrule
\cfg{C0} & 0.9237 & 0.9704 & 0.0550 & 0.0195 & --- & --- & --- \\
\cfg{C1} & 0.9237 & 0.9704 & 0.0550 & 0.0195 & 0.0\% & 1.0000 & 0.00 \\
\cfg{C2} & 0.9188 & 0.9617 & 0.0650 & 0.0292 & 1.0\% & 0.9846 & 0.90 \\
\cfg{C3} & 0.9130 & 0.9516 & 0.0725 & 0.0326 & 1.5\% & 0.9662 & 4.19 \\
\cfg{C4} & 0.9130 & 0.9516 & 0.0725 & 0.0326 & 1.5\% & 0.9662 & 4.19 \\
\cfg{C5} & 0.8902 & 0.9128 & 0.1075 & 0.0630 & 5.0\% & 0.9175 & 5.72 \\
\cfg{C6} & 0.9250 & 0.9670 & 0.0600 & 0.0174 & 1.75\% & 0.9456 & 6.58 \\
\cfg{C7} & 0.8658 & 0.8856 & 0.1350 & 0.0730 & 6.5\% & 0.8331 & 9.78 \\
\cfg{C8} & 0.8510 & 0.8677 & 0.1500 & 0.0745 & 7.5\% & 0.8193 & 10.30 \\
\cfg{C9} & 0.7825 & 0.7607 & 0.2275 & 0.1170 & 12.75\% & 0.6903 & 13.44 \\
\bottomrule
\end{tabular}
\end{table}

\Cref{tab:quality} reports quality metrics. Degradation stays small up to
\cfg{C4}: $-0.0107$ $\kappa_w$ and 6 flips out of 400, all by a single level,
of which one crosses the clinically structuring 2/3B boundary. Strikingly,
\cfg{C6} (simulated INT4) obtains a \emph{higher} $\kappa_w$ than the reference
($+0.0012$) and the best ECE of the series, although its embedding is more
perturbed than \cfg{C3}'s (cosine 0.9456 vs.\ 0.9662). For \cfg{C7}--\cfg{C9},
embedding similarity collapses to 0.69--0.83, against 0.92--1.00 for
\cfg{C0}--\cfg{C6}.

\begin{table}[t]
\centering
\small
\caption{One-sided 95\% upper bounds of degradation (paired bootstrap, 2{,}000
replicates) and verdict. A configuration is retained iff all three bounds are
strictly below $\delta=0.05$.}
\label{tab:verdict}
\begin{tabular}{@{}lcccl@{}}
\toprule
Cfg. & $U_{\kappa}$ & $U_{\text{F1}}$ & $U_{\text{MAE}}$ & Verdict \\
\midrule
\cfg{C1} & 0.0000 & 0.0000 & 0.0000 & \textcolor{acc}{Retained} \\
\cfg{C2} & 0.0097 & 0.0188 & 0.0200 & \textcolor{acc}{Retained} \\
\cfg{C3} & 0.0206 & 0.0344 & 0.0300 & \textcolor{acc}{Retained} \\
\cfg{C4} & 0.0206 & 0.0344 & 0.0300 & \textcolor{acc}{Retained} \\
\cfg{C5} & 0.0628 & 0.0848 & 0.0800 & \textcolor{rej}{Rejected} \\
\cfg{C6} & 0.0156 & 0.0185 & 0.0225 & \textcolor{acc}{Retained} \\
\cfg{C7} & 0.0896 & 0.1170 & 0.1075 & \textcolor{rej}{Rejected} \\
\cfg{C8} & 0.1110 & 0.1382 & 0.1275 & \textcolor{rej}{Rejected} \\
\cfg{C9} & 0.1897 & 0.2534 & 0.2150 & \textcolor{rej}{Rejected} \\
\bottomrule
\end{tabular}
\end{table}

\Cref{tab:verdict} applies the rule. Six configurations are retained
(\cfg{C0}--\cfg{C4}, \cfg{C6}) and four rejected (\cfg{C5}, \cfg{C7},
\cfg{C8}, \cfg{C9}). Two results stand out. \emph{\cfg{C5} fails while
\cfg{C6} passes}: truncation to 64 tokens is rejected on all three metrics,
whereas 4-bit weight noise is not. And the three techniques that the
no-retraining constraint was expected to defeat (pruning, pruning+INT8,
distillation) fail by a factor of two to four on the margin: the a-priori
exclusion rationale is confirmed by measurement rather than assumed.

\subsection{Unit latency and footprint}

\begin{table}[t]
\centering
\small
\caption{Unit latency (workstation, batch 1, after warm-up) and on-disk size.
Speed-up is the ratio of median latencies to \cfg{C0}. Rejected configurations
are shown to make visible what the rule gives up.}
\label{tab:unit}
\begin{tabular}{@{}lrrrrrl@{}}
\toprule
Cfg. & P50 (ms) & P95 (ms) & Encoder (MB) & Total (MB) & Speed-up & Verdict \\
\midrule
\cfg{C0} & 1032.6 & 1344.0 & 553.0 & 555.4 & --- & ref. \\
\cfg{C1} & 520.7 & 617.7 & 553.0 & 555.4 & $2.0\times$ & \textcolor{acc}{ret.} \\
\cfg{C2} & 148.0 & 150.9 & 553.0 & 555.4 & $7.0\times$ & \textcolor{acc}{ret.} \\
\cfg{C3} & 69.3 & 78.0 & 298.2 & 300.7 & $14.9\times$ & \textcolor{acc}{ret.} \\
\cfg{C4} & 34.6 & 67.8 & 298.2 & 300.7 & $29.8\times$ & \textcolor{acc}{ret.} \\
\cfg{C5} & 33.8 & 38.4 & 298.2 & 300.7 & $30.6\times$ & \textcolor{rej}{rej.} \\
\cfg{C6}$^\dagger$ & 80.2 & 149.7 & 255.4 & 257.8 & $12.9\times$ & \textcolor{acc}{ret.} \\
\cfg{C7} & 60.5 & 125.2 & 485.0 & 487.4 & $17.1\times$ & \textcolor{rej}{rej.} \\
\cfg{C8} & 30.7 & 64.9 & 281.2 & 283.6 & $33.6\times$ & \textcolor{rej}{rej.} \\
\cfg{C9} & 13.2 & 24.2 & 243.6 & 246.0 & $78.0\times$ & \textcolor{rej}{rej.} \\
\bottomrule
\end{tabular}
\par\smallskip\footnotesize $^\dagger$Simulated INT4: quality is real, speed is
not representative of a native kernel.
\end{table}

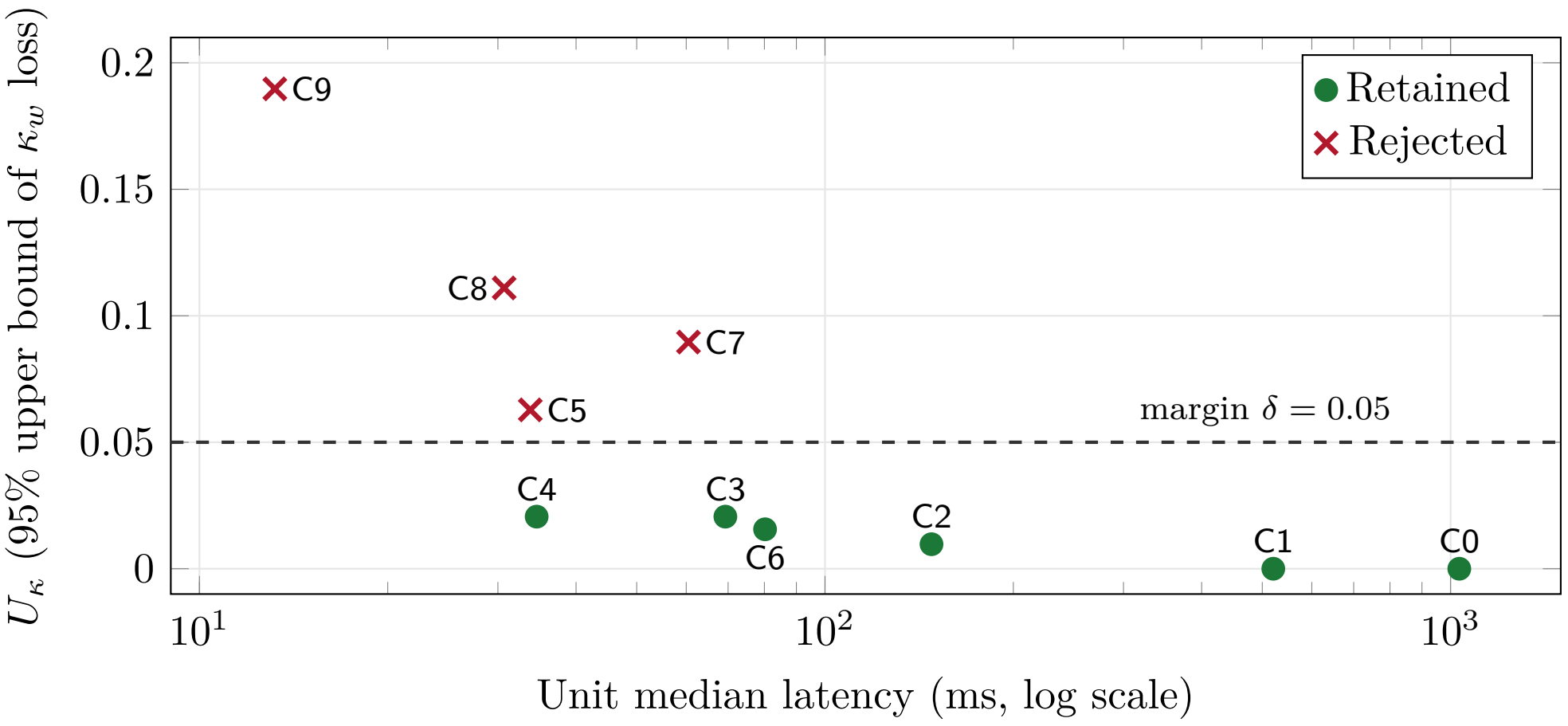
\begin{figure}[t]
\centering
\begin{tikzpicture}
\begin{axis}[
  width=0.82\linewidth, height=6.2cm,
  xmode=log, xmin=9, xmax=1500,
  ymin=-0.01, ymax=0.21,
  ytick={0,0.05,0.10,0.15,0.20}, scaled y ticks=false,
  yticklabel style={/pgf/number format/fixed, /pgf/number format/precision=2},
  xlabel={Unit median latency (ms, log scale)},
  ylabel={$U_\kappa$ (95\% upper bound of $\kappa_w$ loss)},
  grid=major, grid style={gray!20},
  tick label style={font=\small}, label style={font=\small},
  legend style={font=\small, at={(0.98,0.97)}, anchor=north east},
  every node near coord/.append style={font=\scriptsize\sffamily},
]
\addplot[only marks, mark=*, mark size=2.6pt, color=acc] coordinates {(1032.6,0.0) (520.7,0.0) (148.0,0.0097) (69.3,0.0206) (34.6,0.0206) (80.2,0.0156)};
\addlegendentry{Retained}
\addplot[only marks, mark=x, mark size=3.6pt, very thick, color=rej] coordinates {(33.8,0.0628) (60.5,0.0896) (30.7,0.111) (13.2,0.1897)};
\addlegendentry{Rejected}
\node[font=\scriptsize\sffamily, anchor=south] at (axis cs:1032.6,0.0) {C0};
\node[font=\scriptsize\sffamily, anchor=south] at (axis cs:520.7,0.0) {C1};
\node[font=\scriptsize\sffamily, anchor=south] at (axis cs:148.0,0.0097) {C2};
\node[font=\scriptsize\sffamily, anchor=south] at (axis cs:69.3,0.0206) {C3};
\node[font=\scriptsize\sffamily, anchor=south] at (axis cs:34.6,0.0206) {C4};
\node[font=\scriptsize\sffamily, anchor=north] at (axis cs:80.2,0.0156) {C6};
\node[font=\scriptsize\sffamily, anchor=west] at (axis cs:33.8,0.0628) {C5};
\node[font=\scriptsize\sffamily, anchor=west] at (axis cs:60.5,0.0896) {C7};
\node[font=\scriptsize\sffamily, anchor=east] at (axis cs:30.7,0.111) {C8};
\node[font=\scriptsize\sffamily, anchor=west] at (axis cs:13.2,0.1897) {C9};
\addplot[dashed, thick, color=ink, domain=9:1500, samples=2] {0.05};
\node[font=\scriptsize, anchor=south west] at (axis cs:300,0.05) {margin $\delta=0.05$};
\end{axis}
\end{tikzpicture}
\caption{Latency versus the upper bound on $\kappa_w$ degradation. A Pareto
front would favour \cfg{C9}, \cfg{C8} and \cfg{C5}; the non-inferiority rule
rejects all three. (Acceptance requires all three metrics; $U_\kappa$ is
shown for readability.)}
\label{fig:pareto}
\end{figure}

\Cref{tab:unit,fig:pareto} contain the central trade-off. \cfg{C9} is
$78\times$ faster than the reference and halves the footprint---and is
rejected: it flips one patient in eight (51/400), ten of them by two levels.
Reporting its speed without its verdict would be misleading. \cfg{C4} reaches
$29.8\times$ and shrinks the encoder from 553 to 298\,MB for six single-level
flips. It is this ratio, not raw speed, that justifies \cfg{C4}.

\begin{table}[t]
\centering
\small
\caption{Structured FFN pruning sweep (no retraining).}
\label{tab:prune}
\begin{tabular}{@{}cccc@{}}
\toprule
Pruning rate & Neurons kept & Reduction & Cosine to FP32 \\
\midrule
10\% & 33{,}168 & 10.0\% & 0.9164 \\
20\% & 29{,}484 & 20.0\% & 0.7903 \\
30\% & 25{,}800 & 30.0\% & 0.7244 \\
40\% & 22{,}116 & 40.0\% & 0.6191 \\
\bottomrule
\end{tabular}
\end{table}

\Cref{tab:prune} shows that pruning degrades the embedding steeply and without
plateau: at 20\% the cosine is already below 0.80, whereas INT8, which
compresses the footprint more, stays at 0.966. Representation distillation
converges cleanly yet yields the most degraded configuration of the campaign:
a four-block student aligned on the \texttt{[CLS]} vector alone does not
reconstruct the representation that the tree thresholds rely on. Training
convergence is not evidence of decision fidelity. Finally, graph-level optimisation via ONNX export, often presented as
lossless, was investigated and abandoned. Its only documented outcome is a side
effect: installing the export toolchain silently upgraded the gradient-boosting
library and shifted near-threshold predictions (\cref{sec:setup}). No exported
configuration was evaluated under the decision rule, so we report graph export
as \emph{untested} on this pipeline rather than as a negative result.

\subsection{Serving cost under load}
\label{sec:res-deploy}

\begin{table}[t]
\centering
\small
\caption{Serving KPIs of the six retained configurations on two
wattmeter-instrumented Grid'5000 nodes. Latencies in ms; energy in joules per
request (whole-node power, idle included). All runs: 100\% success.}
\label{tab:deploy}
\setlength{\tabcolsep}{4.5pt}
\begin{tabular}{@{}llr rrrr rrrr@{}}
\toprule
& & Idle & \multicolumn{4}{c}{Concurrency 8} & \multicolumn{4}{c}{Concurrency 32} \\
\cmidrule(lr){4-7}\cmidrule(lr){8-11}
Node & Cfg. & (W) & P50 & P95 & req/s & J/req & P50 & P95 & req/s & J/req \\
\midrule
\multirow{6}{*}{\shortstack[l]{Rennes/\\paradoxe}}
& \cfg{C0} & 167.2 & 615 & 1100 & 10.34 & 53.11 & 2628 & 4534 & 10.78 & 50.79 \\
& \cfg{C1} & 197.1 & 659 & 1261 & 10.69 & 48.76 & 3446 & 4191 & 9.00 & 59.15 \\
& \cfg{C2} & 196.7 & 307 & 534 & 22.94 & 22.35 & 1229 & 1534 & 25.80 & 20.20 \\
& \cfg{C3} & 203.7 & 307 & 806 & 20.86 & 21.10 & 1008 & 1843 & 29.30 & 15.60 \\
& \cfg{C4} & 192.6 & 301 & 535 & 24.61 & 18.12 & 1043 & 1682 & 28.40 & 16.75 \\
& \cfg{C6} & 197.3 & 316 & 661 & 21.42 & 22.99 & 1501 & 2138 & 19.74 & 26.76 \\
\midrule
\multirow{6}{*}{\shortstack[l]{Nancy/\\gros}}
& \cfg{C0} & 72.0 & 1090 & 1221 & 7.31 & 14.03 & 4592 & 5805 & 6.63 & 19.75 \\
& \cfg{C1} & 96.0 & 1128 & 1258 & 6.95 & 13.56 & 4686 & 5000 & 6.75 & 18.55 \\
& \cfg{C2} & 80.0 & 396 & 571 & 19.31 & 2.73 & 1604 & 1741 & 19.70 & 6.37 \\
& \cfg{C3} & 96.0 & 304 & 409 & 25.82 & 3.10 & 1197 & 1312 & 26.39 & 3.88 \\
& \cfg{C4} & 72.0 & 304 & 400 & 26.22 & 2.94 & 1165 & 1314 & 26.94 & 3.29 \\
& \cfg{C6} & 96.0 & 408 & 511 & 19.46 & 2.73 & 1594 & 1743 & 19.71 & 5.11 \\
\bottomrule
\end{tabular}
\end{table}

\Cref{tab:deploy} compares the reference and its retained variants. Relative
to \cfg{C0}, \cfg{C4} reduces median latency by $2.0\times$ (concurrency 8)
to $2.5\times$ (32) on Rennes and by $3.6\times$ to $3.9\times$ on Nancy;
throughput rises by $2.4$--$2.6\times$ and $3.6$--$4.1\times$ respectively;
energy per prediction falls by $2.9$--$3.0\times$ on Rennes and $4.8$--$6.0\times$
on Nancy. Thread tuning (\cfg{C1}) brings nothing under load and sometimes
hurts. \cfg{C6}'s weaker figures are expected, as its INT4 path is simulated.

The older, smaller node is markedly more frugal: at identical configuration,
energy per prediction is $5.1$--$6.2\times$ lower on Nancy for \cfg{C4} and
$8.2\times$ lower for \cfg{C2} at concurrency 8. This must be read correctly.
Because energy is whole-node, joules per request are approximately node power
divided by throughput; at \cfg{C4}/concurrency 8 the Nancy node draws about
77\,W (barely above its 72\,W idle), against about 446\,W on Rennes. The
difference therefore reflects \emph{node sizing relative to load}---a large
dual-socket server running far below capacity---rather than an intrinsic
per-operation efficiency of older CPUs. The practical conclusion still holds:
for this workload, a modest node is the frugal choice.

\subsection{Behaviour under resource envelopes}
\label{sec:res-envelope}

\begin{table}[t]
\centering
\small
\caption{Median latency and throughput of the retained configurations under
kernel-enforced resource envelopes.}
\label{tab:envelope}
\setlength{\tabcolsep}{5pt}
\begin{tabular}{@{}ll rrr rrr@{}}
\toprule
& & \multicolumn{3}{c}{P50 latency (ms)} & \multicolumn{3}{c}{Throughput (req/s)} \\
\cmidrule(lr){3-5}\cmidrule(lr){6-8}
Profile & Cfg. & $c{=}1$ & $c{=}4$ & $c{=}8$ & $c{=}1$ & $c{=}4$ & $c{=}8$ \\
\midrule
\multirow{6}{*}{\shortstack[l]{A: 8 cores,\\8\,GiB}}
& \cfg{C0} & 294 & 616 & 1229 & 3.43 & 6.33 & 6.43 \\
& \cfg{C1} & 306 & 615 & 1287 & 3.28 & 6.35 & 6.22 \\
& \cfg{C2} & 293 & 285 & 395 & 3.46 & 13.90 & 20.59 \\
& \cfg{C3} & 293 & 289 & 309 & 3.30 & 14.09 & 24.72 \\
& \cfg{C4} & 293 & 290 & 308 & 3.46 & 13.92 & 24.86 \\
& \cfg{C6} & 302 & 289 & 399 & 3.43 & 14.00 & 19.50 \\
\midrule
\multirow{6}{*}{\shortstack[l]{B: 12 cores,\\16\,GiB}}
& \cfg{C0} & 297 & 468 & 921 & 3.32 & 8.53 & 8.67 \\
& \cfg{C1} & 306 & 499 & 991 & 3.35 & 8.12 & 8.02 \\
& \cfg{C2} & 307 & 289 & 322 & 3.31 & 13.71 & 23.52 \\
& \cfg{C3} & 307 & 287 & 305 & 3.23 & 14.14 & 26.29 \\
& \cfg{C4} & 293 & 289 & 307 & 3.39 & 13.54 & 25.60 \\
& \cfg{C6} & 302 & 278 & 325 & 3.37 & 14.02 & 23.05 \\
\midrule
\multirow{6}{*}{\shortstack[l]{C: 4 cores,\\8\,GiB}}
& \cfg{C0} & 364 & 1025 & 2044 & 2.70 & 3.82 & 3.88 \\
& \cfg{C1} & 397 & 1023 & 2038 & 2.56 & 3.84 & 3.90 \\
& \cfg{C2} & 305 & 307 & 513 & 3.28 & 12.97 & 14.87 \\
& \cfg{C3} & 306 & 295 & 361 & 3.32 & 13.24 & 21.80 \\
& \cfg{C4} & 307 & 280 & 387 & 3.23 & 13.98 & 21.01 \\
& \cfg{C6} & 306 & 303 & 561 & 3.30 & 13.11 & 14.08 \\
\bottomrule
\end{tabular}
\end{table}

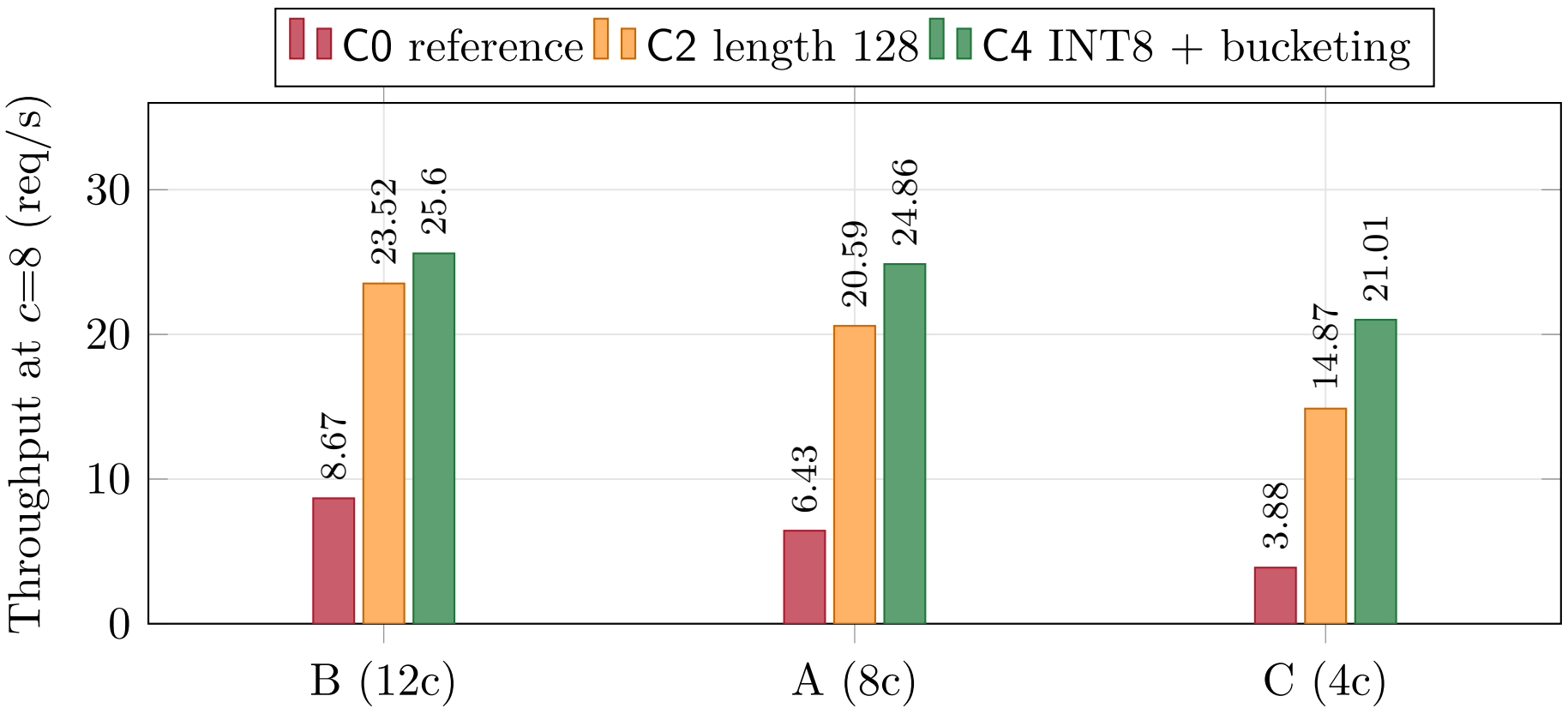
\begin{figure}[t]
\centering
\begin{tikzpicture}
\begin{axis}[
  ybar, bar width=9pt,
  width=0.78\linewidth, height=5.6cm,
  symbolic x coords={B (12c), A (8c), C (4c)},
  xtick=data, ymin=0, ymax=36,
  ylabel={Throughput at $c{=}8$ (req/s)},
  enlarge x limits=0.25,
  legend style={font=\small, at={(0.5,1.03)}, anchor=south, legend columns=3},
  tick label style={font=\small}, label style={font=\small},
  nodes near coords, every node near coord/.append style={font=\scriptsize, rotate=90, anchor=west},
  grid=major, grid style={gray!20},
]
\addplot[fill=rej!70, draw=rej] coordinates {(B (12c),8.67) (A (8c),6.43) (C (4c),3.88)};
\addplot[fill=orange!60, draw=orange!80!black] coordinates {(B (12c),23.52) (A (8c),20.59) (C (4c),14.87)};
\addplot[fill=acc!70, draw=acc] coordinates {(B (12c),25.60) (A (8c),24.86) (C (4c),21.01)};
\legend{\cfg{C0} reference, \cfg{C2} length 128, \cfg{C4} INT8 + bucketing}
\end{axis}
\end{tikzpicture}
\caption{The scarcer the resources, the larger the benefit of compression: the
\cfg{C4}/\cfg{C0} throughput ratio is $3.0\times$ (B), $3.9\times$ (A) and
$5.4\times$ (C).}
\label{fig:envelope}
\end{figure}

\Cref{tab:envelope,fig:envelope} show that compression matters more as
resources shrink. Under profile~C (4 cores), the reference serves 3.9\,req/s
with a two-second median at concurrency 8, while \cfg{C4} serves 21\,req/s
under 400\,ms. Thread tuning is useless under a cap (\cfg{C1} is
indistinguishable from \cfg{C0}), as expected when the kernel already bounds
total CPU time. At concurrency 1, all configurations sit near 300\,ms. We
hypothesise a configuration-independent per-request floor in the serving chain
(gateway, authentication, attribution, persistence) that encoder compression
cannot remove; this interpretation is consistent with our earlier deployment of
the same chain \citep{eimliateu2026} but was not profiled here, and the share
of each component remains to be measured. No failure was observed in any of the 18
combinations: the system slows down, it does not fail.

\section{Discussion}
\label{sec:discussion}

\subsection{Why noise is cheap and truncation is not}
\label{sec:mechanism}
Let $z=f_\theta(x)\in\mathbb{R}^{768}$ be the pooled embedding and
$g(z,s)$ the boosted-tree head, where $s$ are structured variables. Each tree
partitions the input space with axis-aligned splits, so $g$ is piecewise
constant in $z$. A perturbation $\tilde z=z+\varepsilon$ changes a decision
only if it moves some coordinate across a split threshold on an active path
\emph{and} the resulting score change alters the argmax. Two kinds of
perturbation behave very differently in this regime.

\emph{Weight quantisation} adds small, approximately unstructured noise to
$z$. Most patients lie far from the relevant thresholds, so most perturbed
embeddings stay in the same cell, and flips concentrate on the few patients
already near a decision boundary---whose label is, by construction, the least
certain. This is consistent with \cfg{C6} (lower cosine than \cfg{C3}, yet no
$\kappa$ loss) and with the reproducibility incident, where a library update
moved only near-threshold predictions.

\emph{Truncation} is not noise: it deletes the tail of long complaints,
deterministically, for the same patients every time. The induced shift of $z$
is systematic, correlated across coordinates, and concentrated on texts that
carry more clinical content. It is therefore more likely to move whole groups of
patients across thresholds in a consistent direction. Hence the inversion of
the usual risk ranking: in this architecture, sequence length is a more
dangerous lever than numerical precision.

We present this mechanism as an explanation consistent with the data, not as a
demonstrated causal account. The flip counts involved are small (6--7 patients
for \cfg{C3} and \cfg{C6}), and a direct test would stratify flips by complaint
length and by distance to the nearest active threshold. We also note that flip
rate is monotone in embedding cosine across all nine variants, so cosine is a
reasonable label-free \emph{screen}; it is the clinical cost per flip, not
the number of flips, that differs between perturbation types.

\subsection{Implications for regulated clinical models}
For a model that cannot be retrained without a new clinical validation, the
deployable compression space is narrow but non-empty: here, length reduction,
dynamic INT8 and padding bucketing. Pruning and distillation are not
intrinsically poor; they are poor \emph{without} retraining, which is exactly
the constraint a certified model operates under.

The decision rule, more than the metrics, is the transferable contribution.
Reporting a $\kappa$ delta and a latency gain does not tell anyone whether a
configuration is acceptable. A pre-specified margin, a paired uncertainty
bound and a joint criterion turn a description of trade-offs into a decision
procedure---one that rejected four configurations, including the fastest.

Finally, the flip rate with its direction proved more informative than
aggregate metrics: ``6 of 400 patients change level, all by one step, one
across the 2/3B boundary'' communicates clinical risk in a way that a 0.019
macro-F1 difference does not, in line with \citet{hooker2019forget}.

\subsection{Operational recommendations}
\begin{itemize}
  \item \textbf{Configuration.} Deploy \cfg{C4}; keep \cfg{C2} as an FP32
  fallback if INT8 kernels are unavailable on the target CPU.
  \item \textbf{Sizing.} A single node sustains 20--27\,req/s. As an
  illustration, an ED with 100{,}000 visits per year averages about 0.003
  triage requests per second; even a tenfold peak leaves headroom of roughly
  three orders of magnitude. Sizing should therefore target tail latency,
  availability and burst absorption, not nominal throughput.
  \item \textbf{Monitoring.} Saturation manifests as throughput collapse and
  rising tail latency, never as errors (100\% success everywhere). Error rate
  is a poor overload signal for this system; alert on P95/P99.
  \item \textbf{Change control.} Pin and verify library versions at start-up;
  a silent dependency upgrade is a model change in a threshold-based head.
  \item \textbf{Multi-site deployment.} Re-run the non-inferiority procedure on
  each site's data before go-live, since populations and documentation
  practices differ.
\end{itemize}

\subsection{Limitations}
\label{sec:limits}
\begin{itemize}
  \item \textbf{Label mismatch and selection.} The model learns rule-derived
  labels and is evaluated against clinician consensus \citep{eimliateu2026};
  the evaluation sample comes from a single site and was taken in order within
  each level rather than at random. Inter-rater agreement between the two
  senior annotators is not reported. Only paired differences between configurations are
  the object of this paper; absolute values are not a clinical validation.
  \item \textbf{Privacy was not attacked.} Pseudonymisation, upstream access
  control and an immutable log are implemented and functionally tested, but no
  re-identification or membership-inference attack was run. This work thus
  reproduces, on this point, the weakness it identifies in the literature (V2):
  such a study requires real data, which by design never reached the shared
  testbed.
  \item \textbf{Network resilience was not tested.} Edge--cloud failover, loss
  of database connectivity and cache fallback remain design assumptions; only
  resilience to resource scarcity was measured.
  \item \textbf{One architecture.} The two other models are implemented but
  have no trained artefact in this setting; no three-way comparison is made.
  \item \textbf{Hardware fidelity.} No ARM, no accelerator; envelope energy is
  whole-node and not representative of an embedded device.
  \item \textbf{Sample size.} $n=400$ yields stable bounds overall but very
  limited precision on the rarest levels (level~1 represents 0.6\% of the
  sample, i.e.\ two or three visits), whose errors are the costliest.
  \item \textbf{Multiplicity.} Only the pre-specified chain
  \cfg{C1}--\cfg{C4} has family-wise error control; other verdicts are
  exploratory.
  \item \textbf{Simulated INT4.} Its quality result is real; its speed is not.
  \item \textbf{Systematic review.} Three of six intended sources were not
  queryable and a venue-quality criterion was applied at screening; the
  corpus reflects edge-ML measurement practice in ranked venues indexed by
  Scopus, arXiv and PubMed.
\end{itemize}

\subsection{Future work}
Retraining, if permitted, would reopen quantisation-aware training, pruning
with fine-tuning and adversarial distillation \citep{niu2025ader}; \cfg{C9}'s
$78\times$ speed-up makes this attractive, at the regulatory cost of a full
re-validation. The measured latency--throughput--energy curves are exactly
what a learned resource manager needs as a training signal, with an ED
simulator as offline environment. The remaining gaps
before clinical use are a privacy attack study in a controlled environment,
network-failure testing, HIS interoperability, and nurse-perceived latency and
drift measured in a prospective deployment.

\section{Conclusion}
\label{sec:conclusion}
A validated clinical model had a documented decision quality and an
undocumented cost. Without any retraining, a pre-specified non-inferiority
procedure retains a configuration that cuts serving latency by
$2.0$--$3.9\times$ and energy per prediction by $2.9$--$6.0\times$ at a cost of
0.011 weighted kappa and six single-level flips in 400 patients, and that
turns a model unusable on four CPU cores into one serving 21 requests per
second under 400\,ms. In a transformer-to-tree pipeline, numerical noise is
cheap and information loss is not; and in any regulated setting, a compression
result is a decision only once it is stated against a margin fixed in advance.

\section*{Data and Code Availability}
Patient data belong to CHU de Lille and cannot be shared; they were processed
under CNIL reference methodology MR-004. Model weights are not distributed.
The training, compression and benchmarking code is available from the
corresponding author upon reasonable request.

\section*{Ethics Statement}
Retrospective study on pseudonymised data, research not involving human
participants under French law (MR-004). No real patient data was transferred
to the shared experimental platform; load tests used synthetic patients only.

\section*{Acknowledgements}
Experiments presented in this paper were carried out using the Grid'5000
testbed, supported by a scientific interest group hosted by Inria and including
CNRS, RENATER and several Universities as well as other organizations (see
\url{https://www.grid5000.fr}).

\section*{Competing Interests}
\'E.L.\ is the founder of ClassemAI, a company in formation that intends to
develop commercial decision-support software for emergency triage. The other
authors declare no competing interests.

\bibliographystyle{unsrtnat}
\bibliography{references}

\appendix
\section{Per-Paper Resource Indicators in the Reviewed Corpus}
\label{app:corpus}

\begin{small}
\setlength{\tabcolsep}{4pt}
\begin{longtable}{@{}r>{\raggedright\arraybackslash}p{5.6cm}>{\raggedright\arraybackslash}p{2.6cm}>{\raggedright\arraybackslash}p{4.9cm}r@{}}
\toprule
\# & Work & Countries & Resource indicators reported & $n$ \\
\midrule
\endhead
1 & Consensus-free accident detection, IoV \citep{seghir2026iov} & DZ, MX, CL & Latency & 1 \\
2 & Volcanic ash nowcasting \citep{alves2026ash} & PT & Latency & 1 \\
3 & AWTO agentic offloading \citep{yu2026awto} & CN & Latency, memory, bandwidth, makespan & 4 \\
4 & C-AAE anonymising autoencoder \citep{fujimoto2026caae} & JP & Latency, energy, size, memory, bandwidth & 5 \\
5 & C2B-DroneNet \citep{khan2026c2b} & MY, ID & Latency, energy, bandwidth, throughput, makespan & 5 \\
6 & Capsule networks, fault diagnosis (review) \citep{dalian2026capsule} & CN & Size & 1 \\
7 & CardioGPT-ViT \citep{zhang2026cardiogpt} & CN, US & Latency, energy, params/FLOPs & 3 \\
8 & ANFIS for M/M/1/L queue \citep{antala2026anfis} & IN & Throughput & 1 \\
9 & Edge RL for UAV landing \citep{li2026uav} & US & Latency & 1 \\
10 & Edge--cloud collaborative computing (review) \citep{liu2026eccc} & CN, CA & Latency, energy, params/FLOPs, size, memory, bandwidth, throughput, makespan, CPU load & 9 \\
11 & Antenna performance prediction \citep{riaz2026antenna} & PK & Latency, params/FLOPs, size & 3 \\
12 & Explainable retinal DL \citep{sathya2026retinal} & IN & Latency & 1 \\
13 & Wearables and edge LLMs \citep{brunye2026sensing} & US & none & 0 \\
14 & Digital twin, surgical MARL \citep{zhu2026surgical} & CN & Latency, energy, bandwidth & 3 \\
15 & Lightweight skin-lesion segmentation (review) \citep{du2026skin} & ES & Latency, params/FLOPs, throughput & 3 \\
16 & MobileNet-Lite-Health \citep{shaukat2026mobilenet} & PK, SA & Latency, energy, params/FLOPs, memory & 4 \\
17 & NOMA-assisted edge generation \citep{gan2026noma} & CN, UK, HK & Latency, energy, bandwidth & 3 \\
18 & Quantum-inspired oncology \citep{sankaradass2026quantum} & IN & Latency, memory, throughput & 3 \\
19 & Lightweight stress monitoring \citep{montoya2026stress} & ES, SV & Latency, energy, memory & 3 \\
20 & WiAR Wi-Fi activity recognition \citep{puduru2026wiar} & IN, NO, US & Latency, params/FLOPs, size & 3 \\
21 & Single-lead ECG denoising \citep{hu2025ecg} & CN & Latency, params/FLOPs & 2 \\
22 & Sustainable AI in healthcare (review) \citep{alzoubi2025sustainable} & KW & Latency, energy, params/FLOPs & 3 \\
23 & ADER adversarial distillation \citep{niu2025ader} & CN & none & 0 \\
24 & Attention-residual CNN for seizures \citep{akor2025seizure} & UK & Latency, energy, params/FLOPs, size, memory, CPU load & 6 \\
25 & Real-time human identification (synthesis) \citep{datta2025identification} & IN & Energy, throughput & 2 \\
26 & Sustainable federated learning, UAV fog \citep{imandi2025federated} & IN, KR & Energy, params/FLOPs, size, bandwidth & 4 \\
27 & Cardiovascular classification on AI accelerator \citep{lee2025cardiovascular} & TW & Latency, energy & 2 \\
28 & Embedded electronic nose \citep{wei2025enose} & CN & Latency & 1 \\
29 & Two-level dengue diagnosis in fog \citep{r2025dengue} & IN & Size & 1 \\
30 & Building-collapse parameter acquisition \citep{zheng2025collapse} & CN & Params/FLOPs & 1 \\
\bottomrule
\end{longtable}
\end{small}

\end{document}